\documentclass{article}

\usepackage{microtype}
\usepackage{graphicx}
\usepackage{subcaption}
\usepackage{booktabs}

\usepackage{hyperref}

\usepackage[preprint]{icml2027}

\usepackage{amsmath}
\usepackage{amssymb}
\usepackage{array}
\usepackage{multirow}
\usepackage{adjustbox}
\usepackage{colortbl}
\usepackage{placeins}

\input{style/palette.tex}

\definecolor{stRowGray}{HTML}{EFEFEF}
\newcommand{\method}{\textsc{StreamST-WM}}
\newcommand{\best}[1]{\textbf{#1}}
\newcommand{\oursrow}{\rowcolor{stRowGray}}
\newcommand{\pending}{--}
\newcommand{\R}{\mathbb{R}}

\icmltitlerunning{Fast World Models Without Losing Sight of Objects}

\begin{document}

\twocolumn[
  \icmltitle{Fast World Models Without Losing Sight of Objects}

  \begin{icmlauthorlist}
    \icmlauthor{Xingdong Li}{zju}
    \icmlauthor{Junyu Chen}{zju}
    \icmlauthor{Jiaxiang Zhou}{zju}
    \icmlauthor{Fangming Zhao}{zju}
    \icmlauthor{Xiaofei Yue}{bit}
    \icmlauthor{Ziming Zhao}{zju}
  \end{icmlauthorlist}
  \icmlaffiliation{zju}{School of Software Technology, Zhejiang University, Ningbo, China}
  \icmlaffiliation{bit}{School of Computer Science and Technology, Beijing Institute of Technology, Beijing, China}
  \icmlcorrespondingauthor{Ziming Zhao}{zhaoziming@zju.edu.cn}
  \icmlkeywords{World Models, JEPA, Object-Centric Learning, Model-Based Planning}

  \vskip 0.3in
]

\printAffiliationsAndNotice{}

\begin{abstract}
Latent world models built on Joint-Embedding Predictive Architectures (JEPAs) let embodied agents plan directly in a learned feature space, but current designs trade planning speed against object-level detail. Object-centric models keep objects separate, but plan slowly and blur boundaries on coarse patch grids; holistic models plan quickly, but lose objects under occlusion. We show that this trade-off is not inherent, because the two limits arise at separate stages that require different inductive biases. Perception on continuous images needs local spatial precision and multi-scale detail to separate objects from occluders, whereas dynamics and planning over unordered objects benefit from relational attention over compact states. We introduce \method{}, an object-centric world model built around this separation. A feature-pyramid tokenizer follows each object as a pixel-aligned tube and summarizes it into a compact appearance-and-geometry token; a factorized predictor forecasts the whole planning horizon in one pass and matches slots directly on the GPU. Trained offline with simulator masks or prompt-free SAM~2 pseudo-masks, the model runs from raw RGB video alone at test time. Across occluded 2D manipulation, 3D multi-object rollouts, and complex video discovery on a consumer GPU, \method{} plans roughly 30 times faster than a slot-based JEPA baseline and improves closed-loop occluded control over mask-free and same-supervision baselines. Single-factor controls confirm that compact tokens and single-pass prediction drive the speed, while the pyramid tokenizer cuts occluded pose error sixfold and makes the model nine times smaller than a matched ViT control.
\end{abstract}

\section{Introduction}
\label{sec:intro}

Embodied agents have to choose actions in the physical world with the limited compute they carry. An agent that can predict how a scene will respond to its actions can select them by search. A world model provides such predictions, and a planner such as the Cross-Entropy Method (CEM) \citep{cem_rubinstein1999} uses it to simulate many candidate action sequences and execute the best. Predicting future camera images pixel by pixel is costly and spends capacity on visual detail that is irrelevant to the task, so recent world models predict in a learned feature space \citep{lecun2022path,dreamerv3_2023,tdmpc2_2024}. A Joint-Embedding Predictive Architecture (JEPA) \citep{ijepa2023,vjepa2024,vjepa2_2025} encodes each observation into an embedding and trains a predictor to output the embedding of the next observation, so both learning and planning take place in embedding space \citep{dinowm2024}.

\begin{figure*}[t]
\centering
\adjustbox{max width=\textwidth}{\input{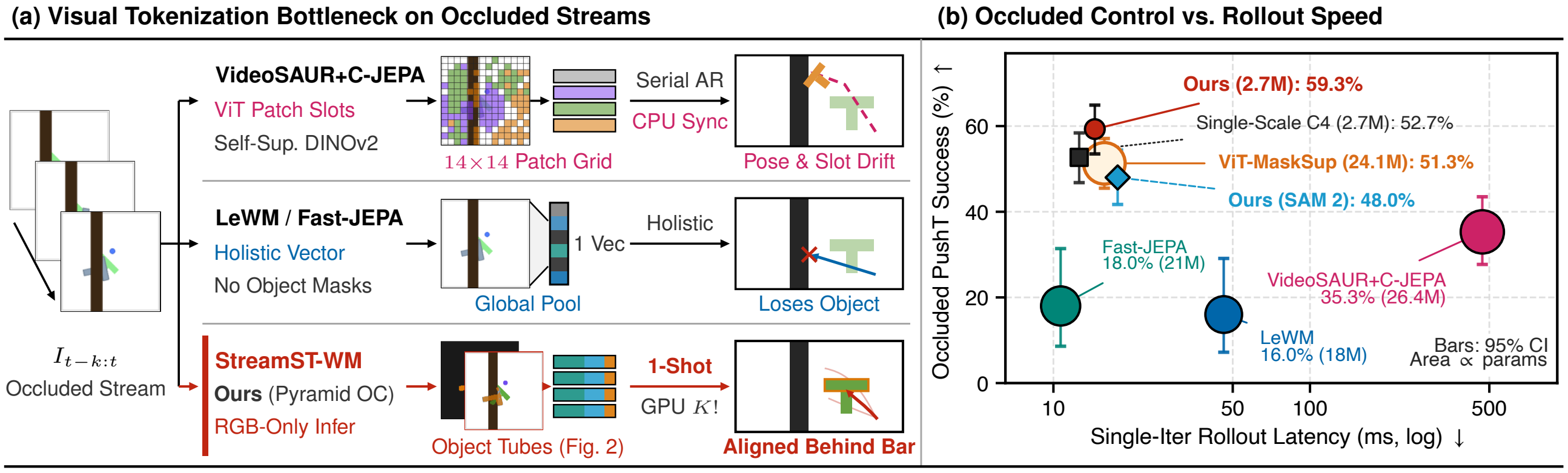}}
\caption{\textbf{Decoupling Planning Speed from Occlusion Robustness.} (a) How each model family tokenizes an occluded stream: ViT patch slots (top), one holistic vector per frame (middle), and our pixel-aligned object tubes feeding a 1-shot predictor (bottom). (b) Closed-loop occluded PushT success against single-iteration rollout latency on an RTX~3060~Ti (log scale); error bars are 95\% CIs and marker area is proportional to parameter count. The same-supervision controls (ViT-MaskSup, Single-Scale $C_4$) share our 1-shot planner.}
\label{fig:pareto}
\end{figure*}

Deploying such a model on an embodied agent asks two things of it. The first is \emph{planning speed}. Every control step simulates hundreds of candidate rollouts on the agent's own hardware, and the agent can react to change only if they finish within a fraction of a second. The second is \emph{occlusion robustness}. Obstacles and the agent's own manipulator often hide part of an object, and the model must still know where the object is and how it is oriented. Both have to hold on modest hardware, which also puts a premium on model size.

Existing visual JEPA world models satisfy at most one. Object-centric models describe a scene as a set of slots, computed on the patch grid of a frozen Vision Transformer (ViT) \citep{cjepa2026,videosaur2023,dinov2_2023}. They keep objects separate, but plan slowly and blur boundaries. Holistic models compress each frame into a single vector \citep{lewm2026,fastjepa2026}. They plan quickly, but the vector carries no notion of individual objects, so an occluded object is easily lost.

As Figure~\ref{fig:pareto}(a) illustrates, these two weaknesses arise at separate stages, each with an inductive bias mismatched to its input. In the top row, VideoSAUR+C-JEPA calls an autoregressive predictor once per future step and synchronizes with the CPU for slot matching in every iteration. Both bottlenecks sit after tokenization and can be removed while the scene stays object-centric. Occlusion robustness is instead decided inside the tokenizer, where a fixed patch grid carries no bias toward object boundaries. On a coarse $14{\times}14$ ViT grid, one patch covers pixels of both the bar and the object, which blurs the boundary and lets the pose drift. Holistic pooling discards spatial locality altogether, so the occluded object vanishes behind the bar. Because the predictor only propagates what the tokenizer supplies, geometric errors introduced at perception are carried into every rollout.

This diagnosis points to matching the inductive bias to each stage of the model. Visual perception runs on continuous pixels where occluder and object meet, so it needs local spatial neighborhoods, translation equivariance, and multi-scale resolution that coarse patch grids lack. A feature pyramid recovers fine boundaries at low cost because a coarse level locates each object and a fine level traces its outline, while a cache of recent pyramids reuses past frames as short-term occlusion memory. Dynamics and planning, by contrast, act on an unordered set of objects rather than a pixel grid, so permutation-equivariant attention over compact states is a much better fit. Once each object is reduced to a small appearance-and-geometry token, the predictor can forecast the entire horizon in one forward pass and compare predicted and goal slots directly on the GPU.

Following this separation, the bottom row of Figure~\ref{fig:pareto}(a) introduces \method{} (\emph{Streaming Spatial-Temporal World Model}), a $2.7$\,M world model built on a cached multi-scale pyramid \citep{lin2017fpn}. Each slot tracks one object as a pixel-aligned tube behind the occluder and feeds a compact token into the single-pass predictor and GPU matcher. The tokenizer trains offline from simulator masks or prompt-free SAM~2 \citep{sam2_2024} pseudo-masks, while the model runs from raw RGB video at test time.

\begin{figure*}[t]
\centering
\adjustbox{max width=\textwidth}{\input{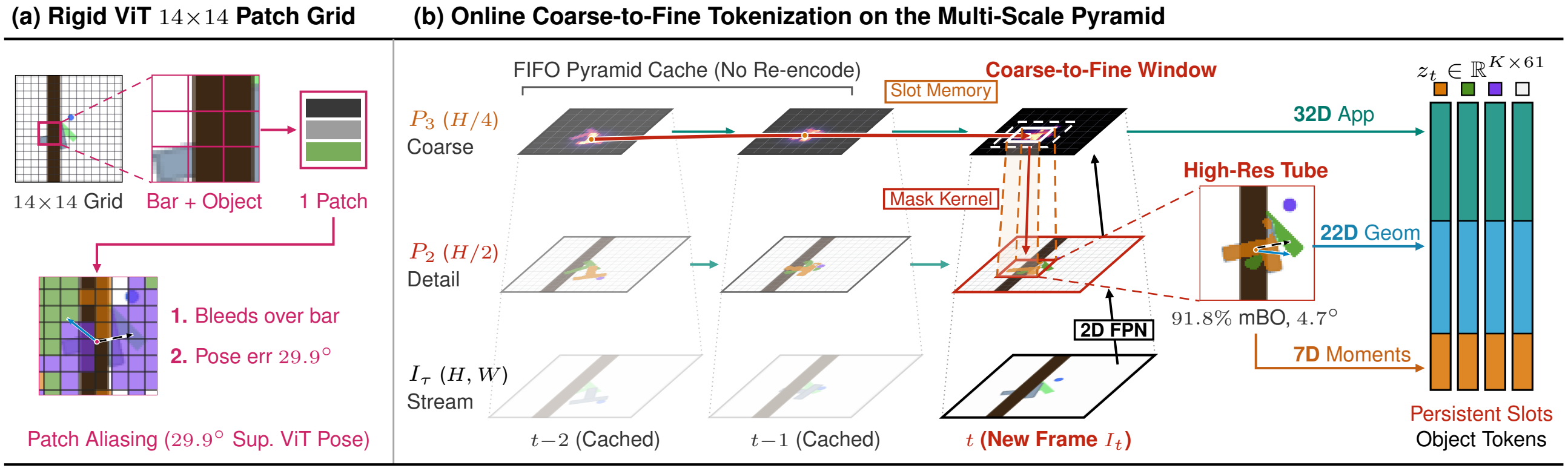}}
\caption{\textbf{Spatial Patch Aliasing vs.\ Online Coarse-to-Fine Pyramid Tokenization.} (a) A rigid $14{\times}14$ ViT patch grid mixes occluder and object pixels inside the same patch, which blurs the object boundary. (b) Our streaming tokenizer encodes only the new frame $I_t$, reuses cached pyramid slices of the previous frames, narrows attention on coarse $P_3$, and slices object masks on detail $P_2$.}
\label{fig:pyramid_concept}
\end{figure*}

\begin{figure*}[t]
\centering
\adjustbox{max width=0.96\textwidth}{\input{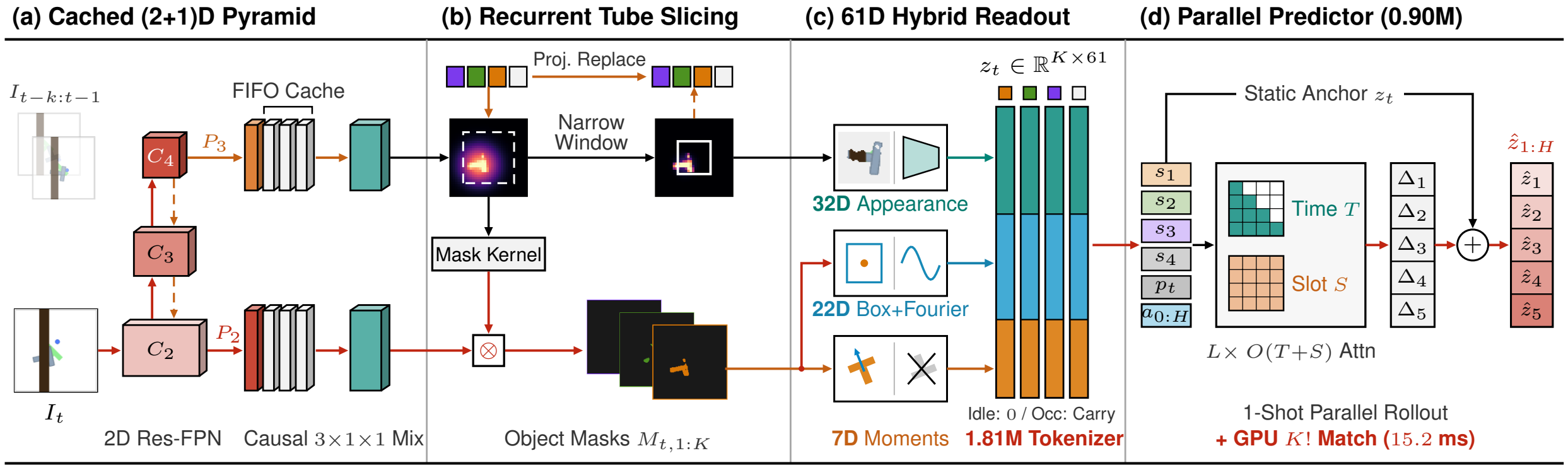}}
\caption{\textbf{Unified Architecture of \method{} ($2.71$\,M Default).} (a) Cached $(2{+}1)$D pyramid: only the new frame passes through the 2D FPN. (b) Recurrent slot memory narrows attention on $P_3$ and slices object masks on $P_2$. (c) Each mask is read out as a 61D appearance-geometry-moment token. (d) The factorized predictor forecasts all $H$ steps in one pass, followed by on-GPU $K!$ matching.}
\label{fig:overview}
\end{figure*}

Our evaluation targets deployment on modest hardware, so we report closed-loop success, model size, and planning latency on one consumer GPU for clean and occluded PushT, 3D OGBench Cube-Double \citep{ogbench2025}, and MOVi\mbox{-}C \citep{kubric2022}. Figure~\ref{fig:pareto}(b) plots occluded PushT success against rollout latency. Holistic baselines sit in the lower left, fast but below $20\%$ success, whereas VideoSAUR+C-JEPA sits at the far right, at roughly $470$\,ms and $35.3\%$ success. \method{} reaches the upper-left corner with a fraction of their parameters, running about 30 times faster than VideoSAUR+C-JEPA at $59.3\%$ success. The figure also includes controls that share our masks, losses, token format, and planner. Swapping the pyramid for a frozen DINOv2 ViT keeps latency near $15$\,ms, but drops success to $51.3\%$, raises occluded pose error roughly sixfold, and inflates the model ninefold. Swapping out the single-pass predictor or GPU matching slows planning with little change in success. Our contributions are as follows.
\begin{itemize}\setlength{\itemsep}{4.5pt}\setlength{\parskip}{0pt}
    \item \textbf{Diagnosis.} We trace speed and occlusion limits of visual JEPA world models to separate stages and mismatched inductive biases via single-factor controls.
    \item \textbf{Pyramid Tokenizer.} An online multi-scale tokenizer that follows each object as a pixel-aligned tube, stays accurate under partial occlusion, and trains from simulator masks or prompt-free SAM~2 pseudo-masks.
    \item \textbf{Planning Stack.} Compact object tokens with a single-pass predictor and on-GPU slot matching, which make object-centric planning practical on a consumer GPU.
\end{itemize}

\section{Method: \method{}}
\label{sec:method}

\paragraph{Problem Setup.}
At step $t$, an agent observes RGB video $I_{1:t}$ ($I_\tau \in \R^{3\times H \times W}$), proprioception $p_{1:t}$, and a goal image $I^*$. An object-centric world model encodes frames into $K$ object tokens $z_t \in \R^{K \times D}$ and goal $z^*$, rolls out actions $a_{t:t+H-1}$ into $\hat{z}_{t+1:t+H}$, and plans via CEM by minimizing slot-matched distance to $z^*$. \method{} ($2.71$\,M, $11$\,MB FP32; Appendix~\ref{sec:appendix}) divides this pipeline into three parts tailored to their inputs: a multi-scale pyramid tokenizer with local convolutional filters and explicit geometry (\S\ref{sec:method_frontend}), a factorized single-pass predictor with causal and permutation-equivariant attention (\S\ref{sec:method_predictor}), and exact on-GPU slot matching without host-CPU synchronization (\S\ref{sec:method_planning}).

\subsection{Online Multi-Scale Pyramid Tokenizer}
\label{sec:method_frontend}

\paragraph{Cached $(2{+}1)$D Feature Pyramid.}
In Figure~\ref{fig:pyramid_concept}(a), static $14{\times}14$ ViT grids alias occluder and object pixels at boundaries \citep{dinov2_2023,cjepa2026,lewm2026}, whereas dense 3D convolutions avoid coarse patches but re-encode the full window each frame. To preserve fine boundaries at streaming cost, the cached $(2{+}1)$D pyramid in Figure~\ref{fig:overview}(a) passes only the new frame $I_t$ through a 2D residual FPN ($C_2$--$C_4$, strides $2, 4, 8$; width $w{=}96$), producing coarse features $P_{3,t}$ ($H/4$) and detail features $P_{2,t}$ ($H/2$). Appending $(P_{2,t}, P_{3,t})$ to parallel FIFO caches of the prior $T_w{-}1$ slices ($T_w{=}6$), drawn as the cached $t{-}2$ and $t{-}1$ planes in Figure~\ref{fig:pyramid_concept}(b), avoids redundant spatial encoding and cuts compute $22.2\times$ vs.\ a dense 3D FPN. At each scale, a causal $(3,1,1)$ depthwise-pointwise block with GroupNorm mixes local motion cues without future leakage.

\paragraph{Recurrent Slot Memory and Coarse-to-Fine Slicing.}
To track object identities across sliding 6-frame windows without per-frame Hungarian matching, the recurrent slot branch in Figure~\ref{fig:overview}(b) maintains a \emph{projected-replacement} memory. Active slots overwrite their learned base queries with LayerNorm-projected prior states to curb drift, while inactive slots keep base queries for new objects. Below the memory branch, $L{=}3$ grouping layers cross-attend over the 6-frame coarse volume $P_3$, narrowing each slot's window via the previous layer's coarse mask logits. Following the coarse-to-fine frustum in Figure~\ref{fig:pyramid_concept}(b), each refined slot then emits a time-conditioned MLP mask kernel that convolves ($\otimes$) the detail map $P_2$ into soft masks $M_{t,k} \in [0, 1]^{H \times W}$, bilinearly upsampled to input resolution.

\paragraph{Hybrid 61D Appearance-Geometry-Moment Tokens.}
Because CEM ranks candidate plans by latent L2 distance to goal slots, including explicit geometry and orientation beside appearance makes the planning cost sensitive to pose without enlarging the token. From each binary silhouette $\hat{M}_{t,k} = \mathbb{I}[M_{t,k} > 0.5]$ of pixel area $a = \sum_{x,y} \hat{M}_{t,k}(x,y)$ on $(x,y) \in \{0,\dots,W{-}1\}\times\{0,\dots,H{-}1\}$, the three readout branches in Figure~\ref{fig:overview}(c) assemble $z_{t,k} \in \R^{61}$ as
\begin{equation}
    z_{t,k} = \bigl[\, z^{\text{app}}_{t,k} \;\|\; z^{\text{geom}}_{t,k} \;\|\; z^{\text{mom}}_{t,k} \,\bigr] \in \R^{32 + 22 + 7}.
    \label{eq:slot61}
\end{equation}
In the top branch, $z^{\text{app}}_{t,k} \in \R^{32}$ decodes mask-pooled pyramid features capturing appearance and 3D perspective cues. In the middle branch, for visible masks ($a > 0$), $z^{\text{geom}}_{t,k} \in \R^{22}$ pairs six statistics,
\begin{equation}
    g_{t,k} = \left[\frac{c_x}{W},\; \frac{c_y}{H},\; \frac{b_w}{W},\; \frac{b_h}{H},\; \sqrt{\frac{a}{HW}},\; v\right] \in \R^6,
    \label{eq:geom6}
\end{equation}
with $F{=}4$ dyadic $\sin/\cos$ Fourier bands ($\omega_f = 2^f\pi$) on $(c_x/W, c_y/H)$, where $(c_x,c_y)$ is the pixel centroid of $\hat{M}_{t,k}$, $(b_w,b_h)$ its bounding extent, and $v = \mathbb{I}[a>0]$ visibility. In the bottom branch, $z^{\text{mom}}_{t,k} \in \R^7$ computes scale- and shift-invariant 2nd- and 3rd-order central moments $[\mu_{20}, \mu_{02}, \mu_{11}, \mu_{30}, \mu_{03}, \mu_{21}, \mu_{12}]$ from $\hat{M}_{t,k}$:
\begin{align}
    \tilde{\Delta}_x &= \frac{(x - c_x)/W}{\sqrt{a/(HW)}}, \quad
    \tilde{\Delta}_y = \frac{(y - c_y)/H}{\sqrt{a/(HW)}}, \nonumber \\
    \mu_{pq} &= \frac{1}{a}\!\sum_{x,y} \hat{M}_{t,k}(x,y)\,\tilde{\Delta}_x^p \tilde{\Delta}_y^q,
    \label{eq:moments}
\end{align}
where 3rd-order skewness breaks the $180^\circ$ eigenvalue ambiguity by distinguishing the inverted silhouette drawn in Figure~\ref{fig:overview}(c) (Eqs.~\eqref{eq:slot61}--\eqref{eq:moments}). When $a{=}0$, \emph{inactive slots} are zeroed across all 61 channels, whereas \emph{tracked-but-occluded slots} causally hold their latest visible ($\le t$) geometry and moments with visibility flag $v{=}0$ (standardized to $-1.0$).

\paragraph{Offline Mask Supervision vs.\ RGB-Only Inference.}
The $1.81$\,M tokenizer is trained offline by minimizing a matched-tube loss over either simulator masks or prompt-free SAM~2 \citep{sam2_2024} pseudo-masks:
\begin{equation}
    \mathcal{L}_{\text{tok}} = \mathcal{L}_{\text{mask}} + \lambda_c \mathcal{L}_{\text{coarse}} + \mathcal{L}_{\text{app}} + \mathcal{L}_{\text{kin}},
    \label{eq:ltok}
\end{equation}
where $\mathcal{L}_{\text{mask}}$ sums focal-BCE and Dice losses on $M_{t,k}$, $\mathcal{L}_{\text{coarse}}$ supervises the intermediate $P_3$ logits, $\mathcal{L}_{\text{app}}$ regresses standardized 32D PCA appearance targets pooled inside each mask, and $\mathcal{L}_{\text{kin}}$ penalizes mask-derived 2D centroid, velocity, acceleration, and Fourier errors (computed strictly from offline masks; Appendix~\ref{sec:app_hparams}). At test time and during closed-loop planning, \textbf{every \method{} variant runs purely from raw RGB video}, without simulator masks, SAM~2 inference, or pretrained DINOv2 weights.

\subsection{Factorized Parallel-Horizon Dynamics}
\label{sec:method_predictor}

Following \citet{cjepa2026}, each frame carries $S = K + 2$ tokens: $K$ object slots projected via a $0.25$\,M LayerNorm adapter reconstructing all $61$ channels, plus proprioceptive ($p_t$) and action ($a_{0:H}$) tokens. Joint attention over $T = T_h + H$ frames scales as $O((TS)^2)$. Instead, the $0.90$\,M parallel predictor in Figure~\ref{fig:overview}(d) ($0.65$\,M core plus adapter) uses $L$ pre-norm blocks that alternate causal temporal attention along $T$ (lower-triangular mask) and bidirectional cross-slot attention across $S$ on $h \in \R^{B \times T \times S \times D_m}$:
\begin{align}
    h &\leftarrow h + \mathrm{MHA}_{\text{time}}\!\bigl(\mathrm{LN}(h);\, \mathcal{M}_{\text{causal}}\bigr), \label{eq:time_attn}\\
    h &\leftarrow h + \mathrm{MHA}_{\text{slot}}\!\bigl(\mathrm{LN}(h)\bigr) + \mathrm{FFN}\!\bigl(\mathrm{LN}(h)\bigr). \label{eq:slot_attn}
\end{align}
This preserves slot permutation equivariance at $O(T{+}S)$ attention cost (Eqs.~\eqref{eq:time_attn}--\eqref{eq:slot_attn}). To forecast all $H$ future steps in one forward pass, each future object and proprioceptive slot starts from the last observed embedding plus a linear identity projection, a learned future query, and a temporal positional embedding, while future action tokens take the embedded candidate actions $a_{t:t+H-1}$. Under $\mathcal{M}_{\text{causal}}$, step $t{+}k$ attends only to frames and actions up to $t{+}k$ and emits a zero-initialized residual $\Delta_k$ added to the skip-connected static anchor $z_{t,s}$ along the top of Figure~\ref{fig:overview}(d),
\begin{equation}
    \hat{z}_{t+k, s} = z_{t, s} + W_{\Delta}\,\mathrm{LN}(h^{(L)}_{t+k, s}) + b_{\Delta},
    \label{eq:residual_anchor}
\end{equation}
trained with multi-step latent MSE over all $H$ steps and $K$ slots ($\mathcal{L}_{\text{wm}} = \frac{1}{HK}\sum_{k,s}\|\hat{z}_{t+k,s} - z_{t+k,s}\|_2^2$) plus adapter reconstruction. One pass evaluates Eq.~\eqref{eq:residual_anchor} across all $H{=}5$ steps, and longer horizons such as $H{=}10$ chain two passes.

\subsection{Exact On-GPU Permutation Matching}
\label{sec:method_planning}

Because the current and goal frames $z^* = \{z^*_1, \dots, z^*_K\}$ are encoded independently, their slot indices may differ. C-JEPA transfers pairwise slot distances from GPU to CPU on every CEM iteration to invoke SciPy's Hungarian solver \citep{hungarian_kuhn1955}, creating a synchronization bottleneck. For scenes with $K \le 6$ slots ($K! = 24$ for $K{=}4$; $720$ for $K{=}6$), we instead cache the permutation table $\Pi \in \{1,\dots,K\}^{K! \times K}$ on the GPU and evaluate exact assignment MSE via one vectorized gather:
\begin{equation}
    \mathcal{J}_{\text{slot}}(\hat{z}^{(n)}_{t+H}, z^*) = \min_{\pi \in \mathfrak{S}_K} \frac{1}{K} \sum_{s=1}^{K} \left\| \hat{z}^{(n)}_{t+H, s} - z^*_{\pi(s)} \right\|_2^2.
    \label{eq:exact_gpu}
\end{equation}
Eq.~\eqref{eq:exact_gpu} matches SciPy's Hungarian cost to floating-point precision ($< 2\times 10^{-7}$ relative error) with zero host-device transfer; for crowded scenes ($K \ge 8$), batched GPU auction or Sinkhorn solvers provide scalable drop-in alternatives.

\begin{table*}[t]
\centering
\caption{\textbf{Model Size and Planning Latency on One RTX~3060~Ti.} Speedup is vs.\ VideoSAUR+C-JEPA; best object-centric in bold.}
\label{tab:efficiency}
\small
\renewcommand{\arraystretch}{0.86} 
\setlength{\tabcolsep}{4.8pt}
\adjustbox{max width=\textwidth}{%
\begin{tabular}{@{}lccccccc@{}}
\toprule
\textbf{Method} & \textbf{Params (M)} & \textbf{Size (MB)} & \textbf{Frame Enc.\ (ms)} & \textbf{Iter.\ (ms)} & \textbf{Speedup} & \textbf{Rollouts / Plan} & \textbf{Full Plan (s)} \\
\midrule
\multicolumn{8}{@{}l}{\textit{Holistic World Models (Non-Object-Centric; $16$--$18\%$ occluded PushT)}} \\
LeWM\textsuperscript{$\ddagger$} & 18.03 & 69 & 2.58 & 46.11 & 10.2$\times$ & 9,000 & 1.3 \\
Fast-JEPA\textsuperscript{$\dagger$} & 20.98 & 84 & \pending & 10.67 & 44.0$\times$ & 128 (Actor) & 0.038 \\
\midrule
\multicolumn{8}{@{}l}{\textit{Object-Centric World Models (Zero-Shot $30{\times}300$ CEM, $H{=}5$)}} \\
VideoSAUR+C-JEPA & 26.40 & 101 & \best{4.36} & 469.5 & 1.0$\times$ & 9,000 & 14.1 \\
ViT-MaskSup-WM (control) & 24.08 & 92 & 8.40 & 15.8 & 29.7$\times$ & 9,000 & 0.47 \\
\method{} (AR predictor) & \best{2.71} & \best{11} & 5.81 & 42.0 & 11.2$\times$ & 9,000 & 1.26 \\
\oursrow \method{} & \best{2.71} & \best{11} & 5.77 & \best{15.2} & \best{30.9$\times$} & 9,000 & \best{0.46} \\
\bottomrule
\end{tabular}}

\vspace{3pt}
\parbox{\textwidth}{\scriptsize \textsuperscript{$\ddagger$}\citet{lewm2026} report $\sim 15$\,M core parameters ($18.03$\,M full checkpoint). \textsuperscript{$\dagger$}Fast-JEPA pairs an amortized actor with $64{\times}2$ CEM ($128$ vs.\ $9{,}000$ rollouts, $38.26$\,ms total).}
\end{table*}

\section{Experiments}
\label{sec:experiments}

Our experiments follow the two requirements of Section~\ref{sec:intro}: planning speed and model size on a consumer GPU (\S\ref{sec:exp_efficiency}), occluded localization and closed-loop control on PushT (\S\ref{sec:exp_pusht}), transfer to 3D manipulation (\S\ref{sec:exp_ogbcube}) and richer video (\S\ref{sec:exp_movic}), and single-factor ablations (\S\ref{sec:ablations}).

\paragraph{Baselines and Controls.}
We compare against slot-based VideoSAUR+C-JEPA \citep{videosaur2023,cjepa2026} and two holistic models, LeWM \citep{lewm2026} and Fast-JEPA \citep{fastjepa2026}. These baselines use no masks, whereas our tokenizer is trained with them, so we add two controls that receive exactly our supervision. ViT-MaskSup-WM replaces the pyramid with a frozen DINOv2 ViT-S/14 and a mask head, and Single-Scale $C_4$ restricts our CNN to one stride-8 feature map. Both share our masks, losses, data splits, 61D token, and single-pass predictor, so any difference between a control and \method{} comes purely from the tokenizer architecture.

\paragraph{Protocol.}
All timings are taken on one RTX~3060~Ti. Closed-loop success is the fraction of evaluation episodes in which the goal is reached. On occluded PushT, where the main comparison is made, \method{} and the two controls are each trained three times from different seeds, and we report the mean and standard deviation across trainings. Figures additionally show exact Clopper--Pearson $95\%$ intervals over the pooled episodes, and paired comparisons use the exact McNemar test. Appendix~\ref{sec:app_results} lists episode counts, per-training scores, and latency profiles.

\subsection{Planning Speed and Model Size}
\label{sec:exp_efficiency}

Table~\ref{tab:efficiency} reports the cost of planning. \method{} evaluates one CEM iteration in $15.2$\,ms, about $31$ times faster than VideoSAUR+C-JEPA and three times faster than LeWM, so a full plan takes under half a second where the slot-based baseline needs $14$\,s. With $2.71$\,M parameters, the model is also $7$ to $10$ times smaller than the three baselines. Fast-JEPA reaches an even lower plan latency by a complementary route, in which a warm-start actor proposes the plan and CEM refines it with $128$ rollouts instead of our $9{,}000$. This strategy could be paired with our world model.

Where does the speed come from? ViT-MaskSup-WM keeps our token and predictor and changes only the tokenizer, and it needs $15.8$\,ms per iteration, practically the same as \method{}. Replacing the single-pass predictor by an autoregressive one, in contrast, raises the cost to $42.0$\,ms. Planning speed is therefore set by the compact token and the single-pass predictor, as the diagnosis in Section~\ref{sec:intro} anticipates, and the tokenizer can be chosen for accuracy. The pyramid still helps deployment in two ways. It makes the model $8.9$ times smaller than the ViT control, and it encodes a frame in $5.77$\,ms instead of $8.40$\,ms, though the single-vector encoder of LeWM is faster still. Encoding and prediction each account for about half of an iteration, and slot matching adds no measurable time (Appendix~\ref{sec:app_timing}).

\begin{figure*}[t]
\centering
\includegraphics[width=\textwidth]{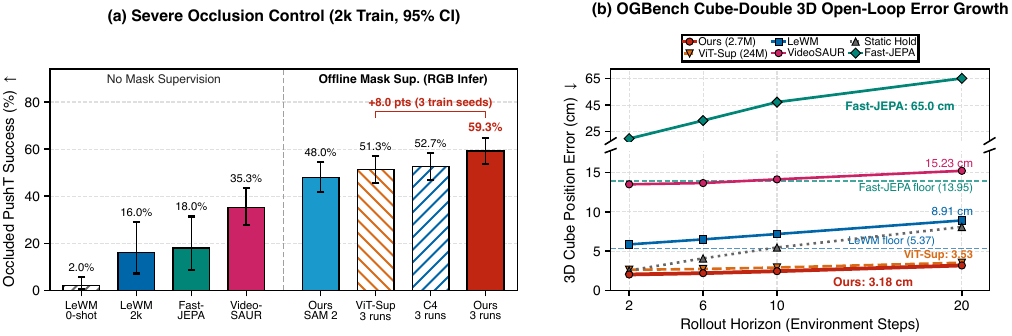}
\caption{\textbf{Occluded PushT Success and 3D Rollout Error.} (a) Closed-loop PushT success under the vertical-bar occluder; error bars are exact Clopper-Pearson 95\% CIs and hatched bars are the two same-supervision controls. (b) Open-loop 3D cube position error on OGBench Cube-Double as a function of rollout horizon (broken vertical axis); dashed lines mark the probe error on true frames.}
\label{fig:quant_dynamics}
\end{figure*}

\subsection{Occlusion Robustness on PushT}
\label{sec:exp_pusht}

\begin{table}[t!]
\centering
\caption{\textbf{Closed-Loop Planning Success on PushT (\%).} Values with $\pm$ are the mean and standard deviation over three independent trainings. Every model plans from RGB frames alone at test time.}
\label{tab:pusht}
\footnotesize
\renewcommand{\arraystretch}{1.0} 
\setlength{\tabcolsep}{3.4pt}
\adjustbox{max width=\columnwidth}{%
\begin{tabular}{@{}lcccc@{}}
\toprule
\textbf{Method} & \textbf{Params (M)} & \textbf{Train Masks} & \textbf{Clean} & \textbf{Occluded} \\
\midrule
\multicolumn{5}{@{}l}{\textit{Holistic World Models}} \\
DINO-WM & \pending & None & 91.3\textsuperscript{p} & \pending \\
Fast-JEPA & 21.0 & None & 90.0\textsuperscript{p} & 18.0 \\
LeWM (trained on clean scenes) & 18.0 & None & \best{94.0} & 2.0 \\
LeWM (retrained with occlusion) & 18.0 & None & \pending & 16.0 \\
\midrule
\multicolumn{5}{@{}l}{\textit{Object-Centric World Models with Unsupervised ViT Slots}} \\
OC-DINO-WM & \pending & None & 60.7\textsuperscript{p} & \pending \\
OC-JEPA & \pending & None & 76.0\textsuperscript{p} & \pending \\
C-JEPA & 26.4 & None & 88.7\textsuperscript{p} & \pending \\
VideoSAUR+C-JEPA & 26.4 & None & \pending & 35.3 \\
\midrule
\multicolumn{5}{@{}l}{\textit{Object-Centric World Models with Our 61D Token and 1-Shot Predictor}} \\
ViT-MaskSup-WM & 24.1 & Simulator & \pending & 51.3$\pm$3.8 \\
Single-Scale $C_4$ & 2.67 & Simulator & \pending & 52.7$\pm$5.1 \\
\oursrow \method{} & 2.71 & SAM~2 & \pending & 48.0 \\
\oursrow \method{} & 2.71 & Simulator & 87.3 & \best{59.3$\pm$5.7} \\
\bottomrule
\end{tabular}}

\vspace{3pt}
\parbox{\columnwidth}{\scriptsize \textsuperscript{p}Published value. Appendix~\ref{sec:app_pusht} lists episode counts and confidence intervals.}
\end{table}

\paragraph{Setup.}
PushT \citep{pusht_chi2023} asks a pusher to move a T-shaped block onto a goal pose, and we solve it by closed-loop CEM planning. In the occluded variant, a dark vertical bar covering $12\%$ of the image width is composited onto every frame. It hides about a third of the T-block on average, and no model is told where it is (Appendix~\ref{sec:app_occ_sam2}). Unless stated otherwise, models evaluated under occlusion are trained on the same set of $2{,}000$ occluded episodes.

\paragraph{Clean Scenes.}
In Table~\ref{tab:pusht}, holistic models are the strongest without the bar, since a single full-frame embedding keeps every boundary cue and has no slot bottleneck. Among object-centric models, \method{} reaches $87.3\%$ success, on par with the $9.7$ times larger C-JEPA at $88.7\%$ and well ahead of the other slot-based variants.

\paragraph{Occluded Scenes.}
Figure~\ref{fig:quant_dynamics}(a) shows the ranking reverse once the bar is added, splitting mask-free baselines on the left from offline mask-supervised models on the right. On the left, clean-trained LeWM drops to $2.0\%$, retraining LeWM and Fast-JEPA recovers only $16.0\%$ and $18.0\%$ because a single vector loses a partly hidden object, and VideoSAUR+C-JEPA reaches $35.3\%$ by keeping the block in its own slot. Across the dashed divider on the right, our 61D token and single-pass predictor lift the two hatched controls to $51.3\%$ and $52.7\%$, and the pyramid adds the final $7$ to $8$ points to reach $59.3\%$ across three trainings.

\begin{figure*}[t!]
\centering
\includegraphics[width=\textwidth]{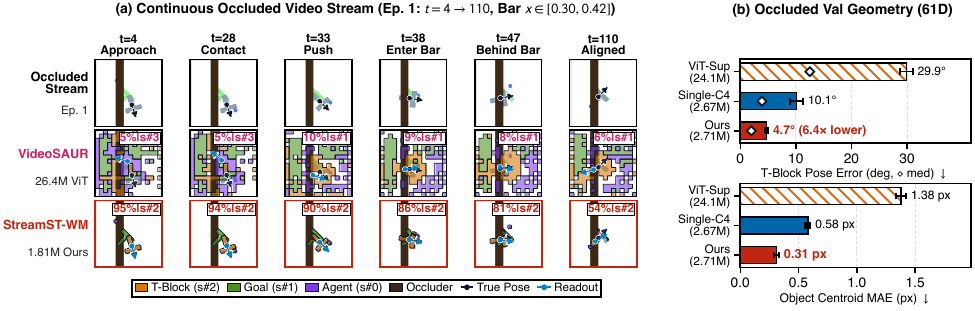}
\caption{\textbf{Tokenization of an Occluded PushT Episode and Resulting Pose Accuracy.} (a) Frames from one occluded PushT validation episode with the slot masks of VideoSAUR (middle) and \method{} (bottom); the dark dashed marker is the true T-block pose, the cyan marker is the moment readout $(c_x, c_y, \theta)$, and each tag gives the per-frame mBO and the slot ID holding the T-block. (b) T-block pose error and centroid MAE on occluded validation frames over three independent trainings (bars: mean$\pm$SD; diamonds: median).}
\label{fig:qual_masks}
\end{figure*}

\paragraph{The Gain Comes from Pose Accuracy.}
Since the three mask-supervised models share one predictor, they differ only in tokenizer outputs. Figure~\ref{fig:qual_masks}(b) separates two spatial inductive biases across three trainings: replacing coarse ViT patches ($29.9^\circ$, $1.38$\,px MAE) with local stride-8 convolutions (Single-Scale $C_4$) cuts pose error threefold to $10.1^\circ$ ($0.58$\,px), and adding multi-scale boundary resolution ($P_2$) halves it again to $4.7^\circ$ ($6.4\times$ lower) and $0.31$\,px ($4.5\times$ lower), with roughly $1^\circ$ spread across trainings. Figure~\ref{fig:qual_masks}(a) traces this on validation episode~1 from approach ($t{=}4$) through occlusion ($t{=}38$--$47$) to alignment ($t{=}110$). VideoSAUR smears patches at $5\%$--$10\%$ mBO and swaps the block from \texttt{s\#3} to \texttt{s\#1} at $t{=}33$, pulling the cyan arrow off the dashed true pose, whereas \method{} locks onto \texttt{s\#2} throughout, holding $81\%$--$86\%$ mBO behind the bar as its cyan readout arrow tracks the true pose.

\paragraph{Variation Across Trainings.}
Closed-loop success varies more between trainings than perception does. \method{} leads in two of the three trainings and is level with the controls in the third, where all three models score between $53\%$ and $57\%$. Pooled over the $300$ paired episodes, its advantage over ViT-MaskSup-WM and Single-Scale $C_4$ is statistically significant under the exact McNemar test, with $p{=}0.015$ and $p{=}0.031$. On a longer $250$-episode evaluation of the first training, the margin over ViT-MaskSup-WM widens to $13.6$ points with $p{=}5.8{\times}10^{-5}$ (Appendix~\ref{sec:app_pusht}).

\paragraph{Training Without Simulator Masks.}
An agent outside a simulator has no access to ground-truth masks, so we also train the tokenizer on pseudo-masks that SAM~2 \citep{sam2_2024} produces without prompts or task-specific labels. These masks are noisier, agreeing with simulator masks at a mean tube IoU of $0.63$ on validation episodes, and closed-loop success falls to $48.0\%$. The model nevertheless stays within $3.3$ points of the simulator-supervised ViT control at one ninth of its size, and it exceeds every baseline trained without masks by at least $12.7$ points.

\subsection{Transfer to 3D Manipulation}
\label{sec:exp_ogbcube}

\begin{table}[t!]
\centering
\caption{\textbf{3D Cube Position Error on OGBench Cube-Double (cm).} A linear probe reads the cube positions from true frames (Static) and after 20-step open-loop rollouts; $z$ and $R^2$ are the height error and the coefficient of determination at 20 steps.}
\label{tab:ogbcube}
\footnotesize
\renewcommand{\arraystretch}{0.94} 
\setlength{\tabcolsep}{3.4pt}
\adjustbox{max width=\columnwidth}{%
\begin{tabular}{@{}lccccc@{}}
\toprule
\textbf{Method} & \textbf{Params (M)} & \textbf{Static $\downarrow$} & \textbf{20-Step $\downarrow$} & \textbf{$z$ $\downarrow$} & \textbf{$R^2$ $\uparrow$} \\
\midrule
Static hold (no motion) & \pending & \pending & 8.08 & \pending & \pending \\
\midrule
\multicolumn{6}{@{}l}{\textit{World Models Without Mask Supervision}} \\
VideoSAUR+C-JEPA & 26.40 & 11.74 & 15.23 & 4.57 & 0.200 \\
LeWM & 18.03 & 5.37 & 8.91 & 1.36 & 0.752 \\
Fast-JEPA & 20.98 & 13.95 & 65.01 & 11.26 & $-$12.0 \\
\midrule
\multicolumn{6}{@{}l}{\textit{Offline Mask Supervision with an Identical 1-Shot Predictor}} \\
ViT-MaskSup-WM & 24.08 & 2.40 & 3.53 & 1.31 & 0.880 \\
\oursrow \method{} & \best{2.71} & \best{1.74} & \best{3.18} & \best{1.21} & \best{0.900} \\
\bottomrule
\end{tabular}}
\end{table}

OGBench Cube-Double \citep{ogbench2025} moves to 3D manipulation of two cubes, with all models trained on the same $500$ episodes. A linear probe reads 3D cube positions from latent states on true frames and across open-loop rollouts of $2, 6, 10$, and $20$ steps from $4{,}800$ starts in $100$ validation episodes. Figure~\ref{fig:quant_dynamics}(b) plots error growth over horizon, alongside static and 20-step metrics in Table~\ref{tab:ogbcube}. Above the axis break in Figure~\ref{fig:quant_dynamics}(b), Fast-JEPA starts past its $13.95$\,cm floor and diverges to $65.0$\,cm. Below the break, VideoSAUR+C-JEPA stays near $14$--$15.23$\,cm, while LeWM climbs from its $5.37$\,cm dashed floor to $8.91$\,cm, crossing the dotted static-hold line ($8.08$\,cm). Along the bottom, \method{} stays bounded at every horizon and finishes at $3.18$\,cm.

The bottom two curves in Figure~\ref{fig:quant_dynamics}(b) separate perception from prediction error. On true frames, ViT-MaskSup-WM starts at $2.40$\,cm vs.\ $1.74$\,cm for the pyramid; with the same predictor, both curves run nearly parallel to $3.53$\,cm vs.\ $3.18$\,cm, confirming that the tokenizer sets the error floor carried through rollout. Exploratory closed-loop replay on $30$ episodes does not reliably separate methods (Appendix~\ref{sec:app_ogb}), so the 3D comparison rests on these rollouts.

\subsection{Object Discovery on Complex Video}
\label{sec:exp_movic}

\begin{table}[b!]
\centering
\caption{\textbf{Object Discovery and 3D Forecasting on MOVi\mbox{-}C \citep{kubric2022}.} Parameter counts refer to the tokenizer.}
\label{tab:movic}
\footnotesize
\renewcommand{\arraystretch}{0.94} 
\setlength{\tabcolsep}{2.6pt}
\adjustbox{max width=\columnwidth}{%
\begin{tabular}{@{}lcccccc@{}}
\toprule
\textbf{Method} & \textbf{Params} & \textbf{FG-ARI} & \textbf{Vid mBO} & \textbf{Img mBO} & \textbf{10-Step F1} & \textbf{Depth Err.} \\
 & \textbf{(M)} & \textbf{$\uparrow$} & \textbf{$\uparrow$} & \textbf{$\uparrow$} & \textbf{$\uparrow$} & \textbf{$\downarrow$} \\
\midrule
\multicolumn{7}{@{}l}{\textit{Unsupervised ViT Slots}} \\
VideoSAUR (published) & 26.30 & 64.8 & 58.9 & \pending & \pending & \pending \\
VideoSAUR (C-JEPA pipeline) & 26.30 & 44.7 & 23.8 & 33.2 & 0.770 & \best{1.03} \\
\midrule
\multicolumn{7}{@{}l}{\textit{Offline Mask Supervision}} \\
ViT-MaskSup (control) & 23.19 & 72.0 & 58.1 & 59.6 & \pending & 1.33 \\
\oursrow \method{} & \best{1.81} & 73.6 & 64.0 & 68.9 & 0.770 & 1.40 \\
\oursrow \method{}-L & 4.80 & \best{78.2} & \best{68.7} & \best{72.3} & \best{0.796} & 1.41 \\
\bottomrule
\end{tabular}}
\end{table}

\begin{table*}[t!]
\centering
\caption{\textbf{Single-Factor Ablations.} Each block changes one component and keeps the rest of the model fixed; gray rows are our design.}
\label{tab:ablations}
\footnotesize
\renewcommand{\arraystretch}{0.84} 
\setlength{\tabcolsep}{4.3pt}
\adjustbox{max width=\textwidth}{%
\begin{tabular}{@{}lllcc@{}}
\toprule
\textbf{Component} & \textbf{Benchmark and Metric} & \textbf{Variant} & \textbf{Cost} & \textbf{Result} \\
\midrule
\multicolumn{5}{@{}l}{\textit{Default \method{} ($2.71$\,M)}} \\
\multirow{2}{*}{1. Spatial scale} & \multirow{2}{*}{Occluded PushT success (\%), three trainings} & Single-scale stride-8 $C_4$ & $2.67$\,M & $52.7{\pm}5.1$ \\
 & & \cellcolor{stRowGray}Multi-scale pyramid & \cellcolor{stRowGray}$2.71$\,M & \cellcolor{stRowGray}\best{$59.3{\pm}5.7$} \\
\midrule
\multirow{3}{*}{2. Temporal modules} & \multirow{3}{*}{Occluded PushT success (\%), first training} & Without $(2{+}1)$D temporal mixing & $2.69$\,M & $60.0$ \\
 & & Without recurrent slot memory & $2.67$\,M & $59.3$ \\
 & & \cellcolor{stRowGray}Full model & \cellcolor{stRowGray}$2.71$\,M & \cellcolor{stRowGray}\best{$65.3$} \\
\midrule
\multirow{2}{*}{3. Adapter target} & \multirow{2}{*}{Clean PushT success (\%), 1 seed} & Without geometry and moments & $2.71$\,M & $44.0$ \\
 & & \cellcolor{stRowGray}Full 61D token & \cellcolor{stRowGray}$2.71$\,M & \cellcolor{stRowGray}\best{$92.0$} \\
\midrule
\multirow{2}{*}{4. Predictor attention} & \multirow{2}{*}{Occluded PushT success (\%), first training} & Joint $O((TS)^2)$, parameter-matched & $0.65$\,M & \best{$66.7$} \\
 & & \cellcolor{stRowGray}Factorized $O(T{+}S)$ & \cellcolor{stRowGray}$0.65$\,M & \cellcolor{stRowGray}$65.3$ \\
\midrule
\multirow{2}{*}{5. Rollout} & \multirow{2}{*}{Clean PushT success (\%), 3 seeds} & Autoregressive, five predictor calls & $42.0$\,ms & $85.3$ \\
 & & \cellcolor{stRowGray}Single pass & \cellcolor{stRowGray}\best{$15.2$\,ms} & \cellcolor{stRowGray}\best{$87.3$} \\
\midrule
\multirow{2}{*}{6. Slot matching} & \multirow{2}{*}{Clean PushT success (\%), 1 seed} & CPU Hungarian solver & $229.5$\,ms\textsuperscript{$\star$} & $90.0$ \\
 & & \cellcolor{stRowGray}GPU gather over $4!{=}24$ permutations & \cellcolor{stRowGray}\best{$15.6$\,ms}\textsuperscript{$\star$} & \cellcolor{stRowGray}\best{$92.0$} \\
\midrule
\multicolumn{5}{@{}l}{\textit{Dense-3D Reference Backbone ($4.10$\,M)}} \\
\multirow{2}{*}{7. Temporal encoding} & \multirow{2}{*}{OGBench static probe error (cm)} & Dense 3D FPN, re-encoded at every step & $58.1$\,GFLOPs & \best{$1.72$} \\
 & & \cellcolor{stRowGray}Cached $(2{+}1)$D pyramid & \cellcolor{stRowGray}\best{$2.61$\,GFLOPs} & \cellcolor{stRowGray}$1.74$ \\
\midrule
\multirow{3}{*}{8. Slot memory update} & \multirow{3}{*}{CLEVRER identity switches (\%), 128 frames} & Free memory gate & $4.11$\,M & $23.4$ \\
 & & Mask-peak gated blend & $4.10$\,M & $5.0$ \\
 & & \cellcolor{stRowGray}Projected replacement & \cellcolor{stRowGray}$4.10$\,M & \cellcolor{stRowGray}\best{$2.4$} \\
\bottomrule
\end{tabular}}

\vspace{2pt}
\parbox{\textwidth}{\scriptsize \textsuperscript{$\star$}Iteration time on an A100; all other timings are measured on the RTX~3060~Ti. Episode counts, confidence intervals, and secondary metrics are listed in Appendix~\ref{sec:app_ablations}.}
\end{table*}

PushT and Cube-Double contain only a few objects with plain textures, so Table~\ref{tab:movic} evaluates the tokenizer alone on visually richer MOVi\mbox{-}C video \citep{kubric2022} with $11$ slots (reporting unsupervised VideoSAUR under both its published protocol and C-JEPA's lower-resolution hard-mask pipeline; Appendix~\ref{sec:app_movic}). Under identical mask supervision, the pyramid is slightly ahead of the frozen DINOv2 control in FG-ARI and raises video mBO from $58.1$ to $64.0$ and image mBO from $59.6$ to $68.9$, with a tokenizer $12.8$ times smaller. Mask overlap is the metric most sensitive to object boundaries, which is where finer resolution acts. Widening the pyramid to $4.80$\,M parameters raises FG-ARI further to $78.2$ and 10-step forecasting F1 from $0.770$ to $0.796$, showing that the compact default is an operating-point choice and scales with capacity. Pretrained ViTs still keep a small edge in monocular depth because global attention sees full-frame perspective and ground-plane cues that foreground-local cropping leaves out, reflecting a direct trade-off between local boundary precision and global scene context.

\subsection{Ablations}
\label{sec:ablations}

\paragraph{Multi-Scale Resolution Matters Most.}
Table~\ref{tab:ablations} changes one component at a time. Restricting the tokenizer to a single stride-8 feature map lowers occluded success from $59.3\%$ to $52.7\%$ and doubles the pose error. Removing temporal mixing or the recurrent slot memory changes success by at most six points on one training, which is within the variation between trainings, so time plays a secondary role when the bar hides the block only partly. Memory matters more when objects disappear entirely. On $128$-frame CLEVRER videos \citep{yi2020clevrer}, the memory update decides whether identities survive, and projected replacement cuts identity switches from $23.4\%$ for a free gate to $2.4\%$.

\paragraph{The Token Needs Explicit Geometry.}
In Block~3 of Table~\ref{tab:ablations}, removing the geometry and moment channels from the adapter's reconstruction target drops clean PushT success from $92.0\%$ to $44.0\%$. Without these channels, the latent L2 planning cost loses sensitivity to object pose and fails to rank goal-directed trajectories accurately.

\paragraph{The Speed Components Cost No Accuracy.}
Factorized attention performs on par with a parameter-matched joint-attention predictor, at $65.3\%$ against $66.7\%$. Single-pass rollout is $2.8$ times faster than an autoregressive one, and GPU matching is $10$ to $15$ times faster than a CPU Hungarian solver depending on the GPU, in both cases with success within two points. A dense 3D FPN that re-encodes the whole window at every step needs $22$ times more compute than the cached pyramid for the same probe accuracy.

\section{Related Work}
\label{sec:related_work}

\paragraph{Latent World Models and JEPA Planning.}
Latent predictive models let agents plan without reconstructing pixels \citep{lecun2022path,dreamerv3_2023,tdmpc2_2024}, and Joint-Embedding Predictive Architectures \citep{ijepa2023,vjepa2024,vjepa2_2025} learn these spaces by predicting target embeddings directly. Building on frozen DINOv2 patches \citep{dinov2_2023}, DINO-WM \citep{dinowm2024} demonstrated zero-shot CEM planning on visual manipulation \citep{pusht_chi2023}. Holistic world models such as LeWM \citep{lewm2026} and Fast-JEPA \citep{fastjepa2026} compress each frame into one global vector for rapid planning, with Fast-JEPA adding an amortized actor to cut CEM rollouts. Our results show that global compression is fragile under occlusion and multi-object 3D motion \citep{ogbench2025}, whereas a compact object-centric stack recovers speed while keeping object identity.

\paragraph{Object-Centric World Models and Video Tracking.}
Slot-based models decompose scenes into permutation-equivariant entities \citep{slotattention2020,savi2022,videosaur2023} on benchmarks such as MOVi\mbox{-}C \citep{kubric2022} and CLEVRER \citep{yi2020clevrer}. C-JEPA \citep{cjepa2026} brought slots to latent planning, but inherited coarse ViT patches, quadratic joint attention, serial rollouts, and host-CPU Hungarian matching \citep{hungarian_kuhn1955}. Separately, multi-scale feature pyramids \citep{lin2017fpn} and memory-based video trackers such as XMem \citep{cheng2022xmem} and SAM~2 \citep{sam2_2024} preserve pixel-accurate masks through occlusion, though they rely on heavy vision backbones rather than compact tokens for control. \method{} distills offline simulator or SAM~2 masks into a lightweight cached pyramid whose 61D tokens directly drive a single-pass dynamics predictor.

\section{Conclusion and Limitations}
\label{sec:conclusion}

We presented \method{}, a $2.71$\,M object-centric JEPA world model that achieves fast planning and occlusion robustness by using distinct priors for perception and dynamics. Controls separate both gains: compact 61D tokens with a single-pass predictor and GPU matching run $30.9\times$ faster than VideoSAUR+C-JEPA ($15.2$\,ms/iter), while the pyramid tokenizer cuts occluded pose error sixfold, shrinks the model $8.9\times$, raises occluded PushT from $51.3\%$ to $59.3\%$ ($48.0\%$ with SAM~2), and lowers 20-step OGBench error to $3.18$\,cm. These results suggest world models need not inherit coarse patch backbones from semantic pretraining; keeping local geometry in tokenization and relational attention in compact dynamics produces smaller models that plan quickly and track occluded objects accurately.

\paragraph{Limitations.}
(1) \textbf{Variance and controls.} Closed-loop success varies by four to six points across trainings, and in one of three runs all matched models score alike despite stable segmentation; our ViT controls freeze DINOv2 as in C-JEPA, leaving fine-tuned ViTs and full-occlusion benchmarks to future work.
(2) \textbf{Shape and depth.} Analytical moments assume rigid bodies, and foreground cropping trades away full-frame depth cues on MOVi\mbox{-}C.
(3) \textbf{Planner and deployment.} A full CEM plan still takes about half a second, 30-episode OGBench replay is inconclusive, and all experiments run in simulation on a desktop GPU, motivating actor warm-starts \citep{fastjepa2026}, GPU auction matching, and physical 3D robot manipulation evaluation.

\FloatBarrier

\bibliography{refs}
\bibliographystyle{icml2027}

\clearpage
\appendix
\section{Implementation Details}
\label{sec:appendix}

This section covers the architecture layout, training settings, and dataset setup needed to reproduce \method{} and both matched-supervision control models.

\subsection{61D Object Token Specification}
\label{sec:app_channels}

Table~\ref{tab:app_channels} breaks down the 61 channels of each slot vector $z_{t,k} \in \R^{61}$. Before world-model training, every channel is standardized using training-split statistics. Unassigned slots are zeroed across all channels; when a tracked object becomes occluded (\texttt{persist\_occluded=True}), its slot carries forward its last visible geometry and moments from frames up to $t$ with visibility $v{=}0$ (standardized to $-1.0$).

\begin{table}[h!]
\centering
\caption{\textbf{61D Object Token Channel Layout.}}
\label{tab:app_channels}
\scriptsize
\setlength{\tabcolsep}{3.5pt}
\adjustbox{max width=\columnwidth}{%
\begin{tabular}{@{}lcl@{}}
\toprule
\textbf{Channels} & \textbf{Dim} & \textbf{Description} \\
\midrule
$0\text{--}31$ & 32 & Mask-pooled pyramid appearance decoded to 32D PCA target \\
$32\text{--}37$ & 6 & Box geometry $[c_x/W,\; c_y/H,\; b_w/W,\; b_h/H,\; \sqrt{a/(HW)},\; v]$ \\
$38\text{--}53$ & 16 & $F{=}4$ dyadic $\sin/\cos$ Fourier bands ($\omega_f{=}2^f\pi$) on $(c_x/W, c_y/H)$ \\
$54\text{--}60$ & 7 & Scale- and shift-invariant moments $[\mu_{20}, \mu_{02}, \mu_{11}, \mu_{30}, \mu_{03}, \mu_{21}, \mu_{12}]$ \\
\bottomrule
\end{tabular}}
\end{table}

\subsection{Training, Planning, and Profiling Hyperparameters}
\label{sec:app_hparams}

Table~\ref{tab:app_hparams} summarizes the shared training, planning, and profiling configuration used across \method{} and both matched-supervision controls (\texttt{recipe\_parity=True}). Every term in $\mathcal{L}_{\text{kin}}$ (Eq.~\eqref{eq:ltok}) is derived strictly from offline training masks rather than simulator state or physics: velocity and acceleration are first- and second-order finite differences of 2D mask centroids across consecutive visible frames. Checkpoints are chosen by validation \texttt{state\_f1}, which scores matched tubes ($\text{IoU} \ge 0.5$) whose predicted mask centroid stays within $1.0$\,px of the validation mask centroid, using simulator masks for simulator-supervised runs and SAM~2 masks for SAM~2 runs.

\begin{table}[h!]
\centering
\caption{\textbf{Shared Training and Planning Hyperparameters.}}
\label{tab:app_hparams}
\scriptsize
\setlength{\tabcolsep}{3.0pt}
\adjustbox{max width=\columnwidth}{%
\begin{tabular}{@{}ll@{}}
\toprule
\textbf{Stage / Setting} & \textbf{Specification} \\
\midrule
\multicolumn{2}{@{}l}{\textit{Tokenizer Training (\texttt{fpn2d\_t}, \texttt{dinov2\_vits14}, \texttt{fpn2d\_single\_c4})}} \\
Architecture & $w{=}96$, \texttt{token\_dim}$=192$, $L{=}3$ grouping layers, $T_w{=}6$ window \\
Optimizer / AMP & AdamW ($\text{lr}{=}3{\times}10^{-4}$, $\text{wd}{=}0.05$, cosine), \texttt{bf16} AMP \\
Schedule & $4{,}000$ steps (PushT 2k / OGBench), warmup $400$, batch $8$ \\
Recurrent rollout & $5$ steps, BPTT $2$, cold-start prob $0.25$, \texttt{memory\_mode=replace} \\
Loss weights & Mask ($1.0$), coarse ($0.5$), geom ($0.25$), vel ($1.0$), \\
 & accel ($0.5$), Fourier ($0.1$), 32D PCA appearance ($1.0$) \\
Model selection & Validation \texttt{state\_f1} ($1.0$\,px mask-centroid tolerance) \\
\midrule
\multicolumn{2}{@{}l}{\textit{Factorized Single-Pass World Model ($0.25$\,M Adapter + $0.65$\,M Predictor)}} \\
Optimizer & AdamW (pred/act $\text{lr}{=}5{\times}10^{-4}$, proprio $\text{lr}{=}1{\times}10^{-4}$), batch $256$ \\
PushT (Clean/Occ.) & $30$ epochs, $K{=}4$, \texttt{frameskip}$=5$, $T_h{=}1$, $H{=}5$ (\texttt{ACTION\_SHOOTING=1}) \\
OGBench Double & $50$ epochs, $K{=}4$, \texttt{frameskip}$=1$, $T_h{=}3$, $H{=}5$, \texttt{num\_masked\_slots}$=1$ \\
Training seeds & Independent full runs, seeds $\{0, 101, 202\}$ (both tok.\ \& WM) \\
\midrule
\multicolumn{2}{@{}l}{\textit{Closed-Loop CEM Planning \& Consumer-GPU Profiling}} \\
PushT CEM & $300$ samples, $30$ iters, $H{=}5$, action block $5$, goal offset $25$ \\
Matching & Exact GPU $K!{=}24$ gather (\texttt{--no-hungarian}); $0.00$\,ms CPU sync \\
PushT eval budget & $50$ episodes/eval seed ($100$/run across 3 trainings $= 300$) \\
OGBench eval & $100$ val episodes ($4{,}800$ starts) at $2, 6, 10, 20$ env steps \\
3060~Ti profiling & PyTorch CUDA sync, $3$ warmup + $10$ timed \texttt{get\_cost} calls ($S{=}300$, $H{=}5$) \\
\bottomrule
\end{tabular}}
\end{table}

\subsection{Occluder Geometry and SAM~2 Pipeline}
\label{sec:app_occ_sam2}

\paragraph{PushT Vertical Bar Occlusion.}
Every RGB frame in the $2{,}000$-episode occluded training split and all closed-loop rollouts is composited with a solid dark vertical bar spanning normalized coordinates $[0.30, 0.00, 0.42, 1.00]$ ($12\%$ of frame width). On the $21$-episode validation split ($2{,}514$ frames), this bar partially hides the T-block in $80.4\%$ of frames ($35.2\%$ mean occluded area) and the goal zone in $98.9\%$ ($34.0\%$ mean occluded area). No ground-truth occluder mask is supplied to any model at test time.

\paragraph{Prompt-Free SAM~2.1 Pseudo-Masks.}
For the label-free variant, we generate offline pseudo-masks on the $2{,}000$ occluded RGB episodes using off-the-shelf SAM~2.1 Hiera-Small (\texttt{configs/sam2.1/sam2.1\_hiera\_s.yaml}). On the initial frame, an automatic $16{\times}16$ point grid proposes candidate regions, and masks covering more than $35\%$ of the image are discarded to remove the static background and vertical bar. The SAM~2 video predictor then tracks up to three remaining foreground masks across the episode without manual prompts or boxes. Against simulator tubes, these pseudo-masks attain $0.700$ mean tube IoU on training episodes and $0.630$ on validation; they feed directly into the standard tokenizer training loop, while test-time inference runs only the $1.81$\,M RGB pyramid encoder.

\section{Evaluation Breakdowns and Profiling}
\label{sec:app_results}

This section reports the latency profiles, episode counts, per-training scores, and protocol details underlying Section~\ref{sec:experiments}.

\subsection{Latency Profiling and Parameter Breakdown}
\label{sec:app_timing}

Table~\ref{tab:app_timing} divides one RTX~3060~Ti planning iteration into its four stages, averaged over $10$ timed calls after $3$ warm-up calls ($S{=}300$, $H{=}5$, with observation and goal encoding amortized across the $10$ calls). Full 30-iteration plan times in Table~\ref{tab:efficiency} conservatively multiply this average by $30$; because frame encoding executes once per plan rather than every $10$ calls, actual 30-iteration latency stays at or below $0.46$\,s (and up to $0.55$\,s at six slots). For batched offline encoding of $32$ frames, the pyramid takes $33.46$\,ms ($956.5$\,fps) against $58.67$\,ms ($545.5$\,fps) for ViT-MaskSup-WM.

Checkpoint sizes in Table~\ref{tab:efficiency} reflect FP32 weights. Within the $24.08$\,M ViT-MaskSup-WM control, $22.06$\,M parameters belong to the frozen DINOv2 ViT-S/14 backbone, $1.13$\,M to the mask head, and $0.90$\,M to the shared predictor; Single-Scale $C_4$ uses $2.67$\,M parameters on a $16{\times}16$ grid. Replacing GPU permutation gathering with a host-CPU Hungarian solver raises A100 iteration latency from $15.6$\,ms to $229.5$\,ms ($14.7\times$, with $92.7\%$ spent in the solver) and slows RTX~3060~Ti iterations by $10.2\times$.

\begin{table}[h!]
\centering
\caption{\textbf{One Planning Iteration on the RTX~3060~Ti (ms).}}
\label{tab:app_timing}
\scriptsize
\setlength{\tabcolsep}{3.5pt}
\adjustbox{max width=\columnwidth}{%
\begin{tabular}{@{}lccccc@{}}
\toprule
\textbf{Model} & \textbf{Encoding} & \textbf{Predictor} & \textbf{Matching} & \textbf{Overhead} & \textbf{Total} \\
\midrule
ViT-MaskSup-WM & 6.86 & 7.93 & 0.00 & 1.03 & 15.8 \\
\oursrow \method{} & 6.37 & 7.91 & 0.00 & 0.94 & 15.2 \\
\bottomrule
\end{tabular}}
\end{table}

\subsection{PushT Episode Counts and Paired Tests}
\label{sec:app_pusht}

Table~\ref{tab:app_pusht} supplements Table~\ref{tab:pusht} with solved-episode counts, and Table~\ref{tab:app_pusht_runs} breaks down per-training scores and paired McNemar tests across the three trainings ($100$ paired episodes per training, $300$ pooled). Clean PushT models train on $18{,}685$ episodes; our local LeWM run sits within two points of the $96.0\%$ success reported by its authors. Under occlusion, retrained LeWM and Fast-JEPA models run for $30$ epochs on the same $2{,}000$-episode split. On an extended five-seed suite ($250$ episodes), the single-run SAM~2 model solves $120/250$ episodes ($48.0\%$), matching the seed-$0$ ViT-MaskSup-WM checkpoint ($120/250$), whereas the seed-$0$ \method{} checkpoint reaches $61.6\%$ ($154/250$, exact McNemar $p{=}5.8{\times}10^{-5}$ over paired runs).

\begin{table}[h!]
\centering
\caption{\textbf{PushT Success (\%) and Episode Counts.} Parentheses report solved over total evaluation episodes; values with $\pm$ are mean and standard deviation over three independent trainings. Every model plans from raw RGB frames at test time.}
\label{tab:app_pusht}
\footnotesize
\setlength{\tabcolsep}{2.6pt}
\adjustbox{max width=\columnwidth}{%
\begin{tabular}{@{}lcccc@{}}
\toprule
\textbf{Method} & \textbf{Params (M)} & \textbf{Train Masks} & \textbf{Clean (\%)} & \textbf{Occluded (\%)} \\
\midrule
\multicolumn{5}{@{}l}{\textit{Holistic World Models}} \\
DINO-WM & \pending & None & 91.3\textsuperscript{p} & \pending \\
Fast-JEPA & 21.0 & None & 90.0\textsuperscript{p} & 18.0 (9/50) \\
LeWM (clean-trained) & 18.0 & None & \best{94.0} (47/50) & 2.0 (3/150) \\
LeWM (retrained occ.) & 18.0 & None & \pending & 16.0 (8/50) \\
\midrule
\multicolumn{5}{@{}l}{\textit{Object-Centric World Models with Unsupervised ViT Slots}} \\
OC-DINO-WM & \pending & None & 60.7\textsuperscript{p} & \pending \\
OC-JEPA & \pending & None & 76.0\textsuperscript{p} & \pending \\
C-JEPA & 26.4 & None & 88.7\textsuperscript{p} & \pending \\
VideoSAUR+C-JEPA & 26.4 & None & \pending & 35.3 (53/150) \\
\midrule
\multicolumn{5}{@{}l}{\textit{Object-Centric (Offline Mask Sup., Identical 61D + Single-Pass)}} \\
ViT-MaskSup-WM & 24.1 & Simulator & \pending & 51.3$\pm$3.8 (154/300) \\
Single-Scale $C_4$ & 2.67 & Simulator & \pending & 52.7$\pm$5.1 (158/300) \\
\oursrow \method{} & 2.71 & SAM~2 & \pending & 48.0 (120/250) \\
\oursrow \method{} & 2.71 & Simulator & 87.3 (131/150) & \best{59.3$\pm$5.7} (178/300) \\
\bottomrule
\end{tabular}}

\vspace{2pt}
\parbox{\columnwidth}{\scriptsize \textsuperscript{p}Published Clean-PushT reference value.}
\end{table}

\begin{table}[h!]
\centering
\caption{\textbf{Occluded PushT Per-Training Success (\%) and Paired Tests.} Wins and losses count paired episodes solved only by \method{} or only by the control, respectively.}
\label{tab:app_pusht_runs}
\scriptsize
\setlength{\tabcolsep}{3.2pt}
\adjustbox{max width=\columnwidth}{%
\begin{tabular}{@{}lcccccc@{}}
\toprule
\textbf{Model} & \textbf{Seed 0} & \textbf{Seed 101} & \textbf{Seed 202} & \textbf{Pooled} & \textbf{Wins / Losses} & \textbf{McNemar $p$} \\
\midrule
ViT-MaskSup-WM & 47 & 54 & 53 & 154/300 & 57 / 33 & 0.015 \\
Single-Scale $C_4$ & 47 & 57 & 54 & 158/300 & 49 / 29 & 0.031 \\
\oursrow \method{} & 64 & 53 & 61 & 178/300 & \pending & \pending \\
\bottomrule
\end{tabular}}
\end{table}

\subsection{Occluded Validation Geometry}
\label{sec:app_geom}

Table~\ref{tab:app_geom} reports the validation geometry behind Figure~\ref{fig:qual_masks}(b), computed over all $2{,}514$ frames of the $21$ occluded validation episodes and averaged across training seeds $0$, $101$, and $202$. Beyond lower mean pose and centroid error, the pyramid cuts median pose error to $2.0^\circ$ versus $12.5^\circ$ for ViT-MaskSup and reaches $91.8\%$ video mBO. The SAM~2 pseudo-mask variant is evaluated from its single training run, where noisier offline masks raise centroid error to $2.50$\,px while keeping occluded video mBO at $68.2\%$.

\begin{table}[h!]
\centering
\caption{\textbf{Occluded Validation Geometry on PushT.} Values with $\pm$ are mean and standard deviation over three independent trainings.}
\label{tab:app_geom}
\scriptsize
\setlength{\tabcolsep}{3.0pt}
\adjustbox{max width=\columnwidth}{%
\begin{tabular}{@{}lcccc@{}}
\toprule
\textbf{Tokenizer} & \textbf{Pose Err.\ ($^\circ$)} & \textbf{Median ($^\circ$)} & \textbf{Centroid MAE (px)} & \textbf{Video mBO (\%)} \\
\midrule
ViT-MaskSup & $29.9{\pm}1.1$ & 12.5 & $1.38{\pm}0.04$ & $58.1{\pm}0.1$ \\
Single-Scale $C_4$ & $10.1{\pm}1.2$ & 3.9 & $0.58{\pm}0.02$ & $78.7{\pm}0.2$ \\
\oursrow \method{} & \best{$4.7{\pm}0.3$} & \best{2.0} & \best{$0.31{\pm}0.02$} & \best{$91.8{\pm}0.3$} \\
\oursrow \method{} (SAM~2) & \pending & \pending & 2.50 & 68.2 \\
\bottomrule
\end{tabular}}
\end{table}

\subsection{OGBench Cube-Double Rollouts and Replay}
\label{sec:app_ogb}

Table~\ref{tab:app_ogbcube} extends Table~\ref{tab:ogbcube} with exploratory closed-loop replay over $30$ episodes from the $500$-train / $100$-validation split. Because $30$ episodes carry wide sampling noise and baselines plan at $H{=}5$ while \method{} is also tested at $H{=}10$, closed-loop replay does not reliably separate methods. Across open-loop horizons of $2$, $6$, $10$, and $20$ environment steps, cube position error grows smoothly from $2.03$ to $2.20$, $2.45$, and $3.18$\,cm for \method{}, staying consistently below ViT-MaskSup-WM ($2.63$, $2.73$, $2.92$, and $3.53$\,cm). On true validation frames, the linear probe for \method{} also achieves tighter height error ($0.48$ vs.\ $0.69$\,cm), yaw error ($5.98^\circ$ vs.\ $9.84^\circ$), and $R^2$ ($0.977$ vs.\ $0.951$, compared to $0.900$ for LeWM and $0.430$ for Fast-JEPA). Fast-JEPA's negative $R^2$ at $20$ steps reflects drift exceeding the mean cube position baseline.

\begin{table*}[t!]
\centering
\caption{\textbf{OGBench Cube-Double Open-Loop Rollouts and Closed-Loop Replay.} 3D Err and $z$ Err are 20-step open-loop cube position and height probe errors with coefficient of determination $R^2$; Replay reports exploratory closed-loop success over 30 episodes.}
\label{tab:app_ogbcube}
\small
\setlength{\tabcolsep}{4.8pt}
\adjustbox{max width=\textwidth}{%
\begin{tabular}{@{}lccccccccc@{}}
\toprule
\textbf{Method} & \textbf{Params} & \textbf{3D Err} & \textbf{$z$ Err} & \textbf{$R^2$} & \textbf{Replay (30 eps)\textsuperscript{$\diamond$}} & \textbf{CEM Dist} & \textbf{Dist.\ Red.} & \textbf{Horizon} & \textbf{Plan Time} \\
 & \textbf{(M)} & \textbf{(cm) $\downarrow$} & \textbf{(cm) $\downarrow$} & \textbf{$\uparrow$} & \textbf{(\%, Solved/30)} & \textbf{(cm) $\downarrow$} & \textbf{(\%) $\uparrow$} & \textbf{Protocol} & \textbf{(ms/st) $\downarrow$} \\
\midrule
\multicolumn{10}{@{}l}{\textit{Unsupervised World Models (No Mask Supervision)}} \\
VideoSAUR+C-JEPA & 26.40 & 15.23 & 4.57 & 0.200 & 16.7 (5/30) & 6.52 & \pending & $H{=}5$ (10 st) & 2530 \\
LeWM & 18.03 & 8.91\textsuperscript{$\dagger$} & 1.36 & 0.752 & 16.7 (5/30) & 7.67 & 16.6 & $H{=}5$ (10 st) & 382 \\
Fast-JEPA & 20.98 & 65.01\textsuperscript{$\star$} & 11.26 & $-$12.0\textsuperscript{$\star$} & 13.3 (4/30) & 6.78 & \best{17.9} & Actor+$64{\times}2$ & \best{57.3} \\
\midrule
\multicolumn{10}{@{}l}{\textit{Offline Mask-Supervised World Models (RGB-Only Inference, Identical Single-Pass Predictor)}} \\
ViT-MaskSup-WM\textsuperscript{$\ddagger$} & 24.08 & 3.53 & 1.31 & 0.880 & \pending & \pending & \pending & Open-loop 20 st & \pending \\
\oursrow \method{} ($H{=}5$) & \best{2.71} & \best{3.18} & \best{1.21} & \best{0.900} & 13.3 (4/30) & \best{6.25} & \pending & $H{=}5$ (10 st) & 469 \\
\oursrow \method{} ($H{=}10$) & \best{2.71} & \best{3.18} & \best{1.21} & \best{0.900} & 23.3 (7/30) & 6.90 & 17.0 & $H{=}10$ (20 st) & 552 \\
\bottomrule
\end{tabular}}

\vspace{3pt}
\parbox{\textwidth}{\scriptsize \textsuperscript{$\ddagger$}Same-supervision frozen DINOv2 control. \textsuperscript{$\diamond$}Exploratory 30-episode sample; differences fall within sampling noise. \textsuperscript{$\dagger$}Static true-frame probe floor: $5.37$\,cm. \textsuperscript{$\star$}Drifts over open-loop rollouts (static floor $13.95$\,cm).}
\end{table*}

\begin{table*}[t!]
\centering
\caption{\textbf{Full Ablation Breakdown with Episode Counts and Secondary Metrics.} Block numbering matches Table~\ref{tab:ablations}; gray rows indicate our design.}
\label{tab:app_ablations}
\footnotesize
\renewcommand{\arraystretch}{0.88}
\setlength{\tabcolsep}{4.5pt}
\adjustbox{max width=\textwidth}{%
\begin{tabular}{@{}lllccc@{}}
\toprule
\textbf{Component} & \textbf{Variant} & \textbf{Benchmark} & \textbf{Cost / Params} & \textbf{Primary Result} & \textbf{Secondary} \\
\midrule
\multicolumn{6}{@{}l}{\textit{A. Default \method{} ($2.71$\,M, $w{=}96$ Cached Pyramid + $0.90$\,M Single-Pass Predictor)}} \\
\multirow{2}{*}{1. Spatial scale} & Single-scale stride-8 $C_4$ & \multirow{2}{*}{Occ.\ PushT (3 runs)} & $2.67$\,M & $52.7{\pm}5.1\%$ (158/300) & $10.1^\circ$ pose \\
 & \cellcolor{stRowGray}Multi-scale pyramid (ours) & & \cellcolor{stRowGray}$2.71$\,M & \cellcolor{stRowGray}\best{$59.3{\pm}5.7\%$} (178/300) & \cellcolor{stRowGray}\best{$4.7^\circ$ pose} \\
\midrule
\multirow{3}{*}{2. Temporal modules} & Without $(2{+}1)$D temporal mixing & \multirow{3}{*}{Occ.\ PushT (seed 0)} & $2.69$\,M & $60.0\%$ (90/150) & $4.2^\circ$ pose \\
 & Without recurrent slot memory & & $2.67$\,M & $59.3\%$ (89/150) & \pending \\
 & \cellcolor{stRowGray}Full model (ours) & & \cellcolor{stRowGray}$2.71$\,M & \cellcolor{stRowGray}\best{$65.3\%$} (98/150) & \cellcolor{stRowGray}$5.0^\circ$ pose \\
\midrule
\multirow{2}{*}{3. Adapter target} & Without geometry and moments & \multirow{2}{*}{Clean PushT (seed 0)} & $2.71$\,M & $44.0\%$ (22/50) & \pending \\
 & \cellcolor{stRowGray}Full 61D token (ours) & & \cellcolor{stRowGray}$2.71$\,M & \cellcolor{stRowGray}\best{$92.0\%$} (46/50) & \cellcolor{stRowGray}\pending \\
\midrule
\multirow{2}{*}{4. Predictor attention} & Joint $O((TS)^2)$, param-matched & \multirow{2}{*}{Occ.\ PushT (seed 0)} & $0.65$\,M pred & \best{$66.7\%$} (100/150) & \pending \\
 & \cellcolor{stRowGray}Factorized $O(T{+}S)$ (ours) & & \cellcolor{stRowGray}$0.65$\,M pred & \cellcolor{stRowGray}$65.3\%$ (98/150) & \cellcolor{stRowGray}\pending \\
\midrule
\multirow{2}{*}{5. Rollout} & Autoregressive (5 predictor calls) & \multirow{2}{*}{Clean PushT (3 eval)} & $42.0$\,ms ($23.8$\,Hz) & $85.3\%$ (128/150) & \pending \\
 & \cellcolor{stRowGray}Single pass (ours) & & \cellcolor{stRowGray}\best{$15.2$\,ms ($65.7$\,Hz)} & \cellcolor{stRowGray}\best{$87.3\%$} (131/150) & \cellcolor{stRowGray}\pending \\
\midrule
\multirow{2}{*}{6. Slot matching} & Host-CPU SciPy Hungarian & \multirow{2}{*}{Clean PushT (seed 0\textsuperscript{$\star$})} & $229.5$\,ms (A100) & $90.0\%$ (45/50) & $10.2\times$ slower (3060~Ti) \\
 & \cellcolor{stRowGray}On-GPU $4!{=}24$ gather (ours) & & \cellcolor{stRowGray}\best{$15.6$\,ms (A100)} & \cellcolor{stRowGray}\best{$92.0\%$} (46/50) & \cellcolor{stRowGray}\best{$14.7\times$ faster (A100)} \\
\midrule
\multicolumn{6}{@{}l}{\textit{B. Dense-3D Reference Backbone ($4.10$\,M Volumetric FPN, $w{=}96$)}} \\
\multirow{2}{*}{7. Temporal encoding} & Dense 3D Volume FPN (re-encoded) & \multirow{2}{*}{OGBCube (val probe\textsuperscript{$\dagger$})} & $58.1$\,GFLOPs / $4.11$\,M & \best{1.72\,cm} & $R^2{=}0.98$ \\
 & \cellcolor{stRowGray}Cached $(2{+}1)$D pyramid (ours) & & \cellcolor{stRowGray}\best{$2.61$\,GFLOPs / $1.81$\,M} & \cellcolor{stRowGray}$1.74$\,cm & \cellcolor{stRowGray}$R^2{=}0.98$ \\
\midrule
\multirow{3}{*}{8. Slot memory update} & Free memory gate & \multirow{3}{*}{CLEVRER\textsuperscript{$\ddagger$} (128-fr)} & $4.11$\,M & $23.4\%$ ID switch & $0.498$ err \\
 & Mask-peak gated blend & & $4.10$\,M & $5.0\%$ ID switch & $0.185$ err \\
 & \cellcolor{stRowGray}Projected replacement (ours) & & \cellcolor{stRowGray}$4.10$\,M & \cellcolor{stRowGray}\best{$2.4\%$ ID switch} & \cellcolor{stRowGray}\best{$0.152$ err} \\
\bottomrule
\end{tabular}}

\vspace{2pt}
\parbox{\textwidth}{\scriptsize \textsuperscript{$\star$}Clean 61D model. \textsuperscript{$\dagger$}Static validation linear probe. \textsuperscript{$\ddagger$}$4.10$\,M dense-3D reference backbone.}
\end{table*}

\subsection{MOVi\mbox{-}C Evaluation Protocols}
\label{sec:app_movic}

Experiments in Table~\ref{tab:movic} use the full Kubric MOVi\mbox{-}C split ($9{,}737$ training and $250$ validation videos) with $11$ slots and $10$-step 3D forecasting. Two rows appear for VideoSAUR because its published evaluation \citep{videosaur2023} operates at $224{\times}224$ with soft bilinear mask upsampling, whereas C-JEPA's world-modeling pipeline trains VideoSAUR on DINOv2 ViT-S/14 for $40\text{k}$ steps (batch size $64$) at $196{\times}196$ with hard masks on the $14{\times}14$ patch grid. Both default \method{} and the ViT-MaskSup control use channel width $w{=}96$; the MOVi\mbox{-}C ViT-MaskSup run evaluates tokenizer discovery and monocular depth without training a separate $10$-step predictor, which accounts for the missing forecasting entry. \method{}-L widens the pyramid to $w{=}160$ ($4.80$\,M parameters).

\subsection{Detailed Ablation Breakdown}
\label{sec:app_ablations}

Table~\ref{tab:app_ablations} expands Table~\ref{tab:ablations} with solved-episode counts and secondary metrics. The spatial-scale comparison pools all three trainings ($300$ paired episodes, exact McNemar $p{=}0.031$), whereas the temporal mixing, slot memory, and joint-attention ablations evaluate three paired seeds on the seed-$0$ checkpoint ($150$ episodes per variant).

\end{document}